\documentclass[10pt,twocolumn,letterpaper]{article}

\usepackage[pagenumbers]{cvpr} 
 
\usepackage{multirow}
\usepackage{makecell}
\usepackage{tabularx}
\definecolor{cvprblue}{rgb}{0.21,0.49,0.74}
\usepackage[pagebackref,breaklinks,colorlinks,allcolors=cvprblue]{hyperref}

\def\paperID{*****} 
\def\confName{CVPR}
\def\confYear{2026}

\title{Efficient Conversion of 3D PBR Meshes to a Relightable Triplane-Based 3D Gaussian Splatting Representation for Transmission}

\author{
Dae Yeol Lee\thanks{Authors with equal contribution.} \quad
Anshul Rai\footnotemark[1] \quad
Birendra Kathariya \quad
Guan-Ming Su\\
Dolby Laboratories, Inc., USA\\
{\tt\small \{dvlee, anshul.rai, birendra.kathariya\}@dolby.com, guanmingsu@ieee.org}
}

\begin{document}
\maketitle

\begingroup
\renewcommand{\thefootnote}{}
\footnotetext{
\copyright~2026 IEEE. Personal use of this material is permitted.
Permission from IEEE must be obtained for all other uses,
in any current or future media, including reprinting/republishing
this material for advertising or promotional purposes,
creating new collective works, for resale or redistribution
to servers or lists, or reuse of any copyrighted component
of this work in other works.
\\
This is the author-accepted version of the paper published in
the IEEE/CVF Conference on Computer Vision and Pattern
Recognition (CVPR) Workshops, 2026, pp. 9011--9019.
}
\endgroup

\begin{abstract}
We propose a framework for converting physically based rendering (PBR) mesh assets into a relightable triplane-based 3D Gaussian Splatting (3DGS) representation compatible with existing video transmission pipelines. The proposed representation augments triplane-based neural Gaussians with bidirectional reflectance distribution function (BRDF) material attributes, including albedo, roughness, and metallicity, enabling physically based rendering under novel viewpoints and environment lighting. To avoid the costly multi-view, multi-illumination render-and-retrain pipeline used in prior approaches, we introduce a mesh-direct supervision strategy that optimizes triplanes and MLPs directly from mesh geometry and UV-aligned material textures via mesh-intersecting ray supervision. Experimental results show that the proposed method enables high-fidelity conversion of mesh material properties while yielding a more compact representation than existing direct mesh-to-3DGS conversion approaches. The proposed framework provides a practical pathway toward a common representation for synthetic and real-captured 3D assets, enabling efficient composition and transmission.
\end{abstract}

\section{Introduction}
\label{sec:intro}
Recently, 3D Gaussian Splatting (3DGS)~\cite{3DGS} has gained significant attention for converting multi-view photo captures into high-quality 3D assets. However, its explicit per-Gaussian representation has limited ability to capture correlations among primitives, making compact transmission challenging. In this direction, various methods have been proposed to exploit redundancy across primitives for more compact representations~\cite{survey1,survey2,survey3,sgs,hac,sog,v3,lee2025compression3dgaussiansplatting,tvgs}. In Scaffold-GS~\cite{sgs} and HAC~\cite{hac}, they use anchor-based representations that group multiple neural Gaussians around shared anchors, enabling spatial redundancy to be encoded efficiently through anchor features. In SOG~\cite{sog} and $V^3$~\cite{v3}, 3DGS attributes are rearranged into 2D planes such that correlated attributes are spatially adjacent, followed by the application of image and video codecs for compression. Triplane-based representations~\cite{lee2025compression3dgaussiansplatting,tvgs} leverage spatial scene structure by projecting 3DGS attributes or features onto 2D planes, enabling video codecs to effectively exploit spatiotemporal redundancy across frames. This compatibility with existing media transmission pipelines makes these approaches practical for deployment.

Meshes are a widely used representation for synthetic 3D assets in gaming and virtual production. They are compatible with physically based rendering (PBR) engines that enable realistic lighting and material interactions. If the rich set of synthetic mesh assets, together with their well-defined physical attributes, can be converted into a common representation shared with the growing number of 3DGS-based assets reconstructed from real-world photo captures, it could enable seamless editing, composition, and rendering for new spatial experiences.

Currently, converting a PBR mesh to a 3DGS representation involves a multi-stage and cumbersome process. The synthetic asset is rendered from multiple camera viewpoints under varying environment lighting, and a relightable 3DGS model \cite{gShader,gsid,gsir,R3DG2023} is then trained on the rendered images, where illumination properties are inferred through inverse rendering by decomposing lighting and material components. A recent method bypasses full 3DGS retraining by directly converting a PBR mesh into Gaussians and transferring material properties from mesh textures to Gaussian attributes~\cite{mesh2splat}. However, the method relies on dense texture-aligned Gaussian generation, leading to a large number of explicitly parameterized 3D Gaussians and increased transmission overhead.

In this paper, we address the limitations of existing PBR-mesh-to-3DGS conversion by introducing a relightable and deployable representation that can be transmitted efficiently. Building on TV-GS~\cite{tvgs}, we extend its triplane-based anchor-guided neural Gaussian representation to incorporate BRDF material properties and introduce an efficient mesh-direct supervision framework that transfers structural and material information from synthetic PBR meshes without costly multi-view, multi-illumination rendering or retraining from rendered images. Fig. \ref{fig1:overview} provides a high level overview of the proposed framework. The key contributions are as follows:

\begin{figure}[t]
  \centering

   \includegraphics[width=1.0\linewidth]{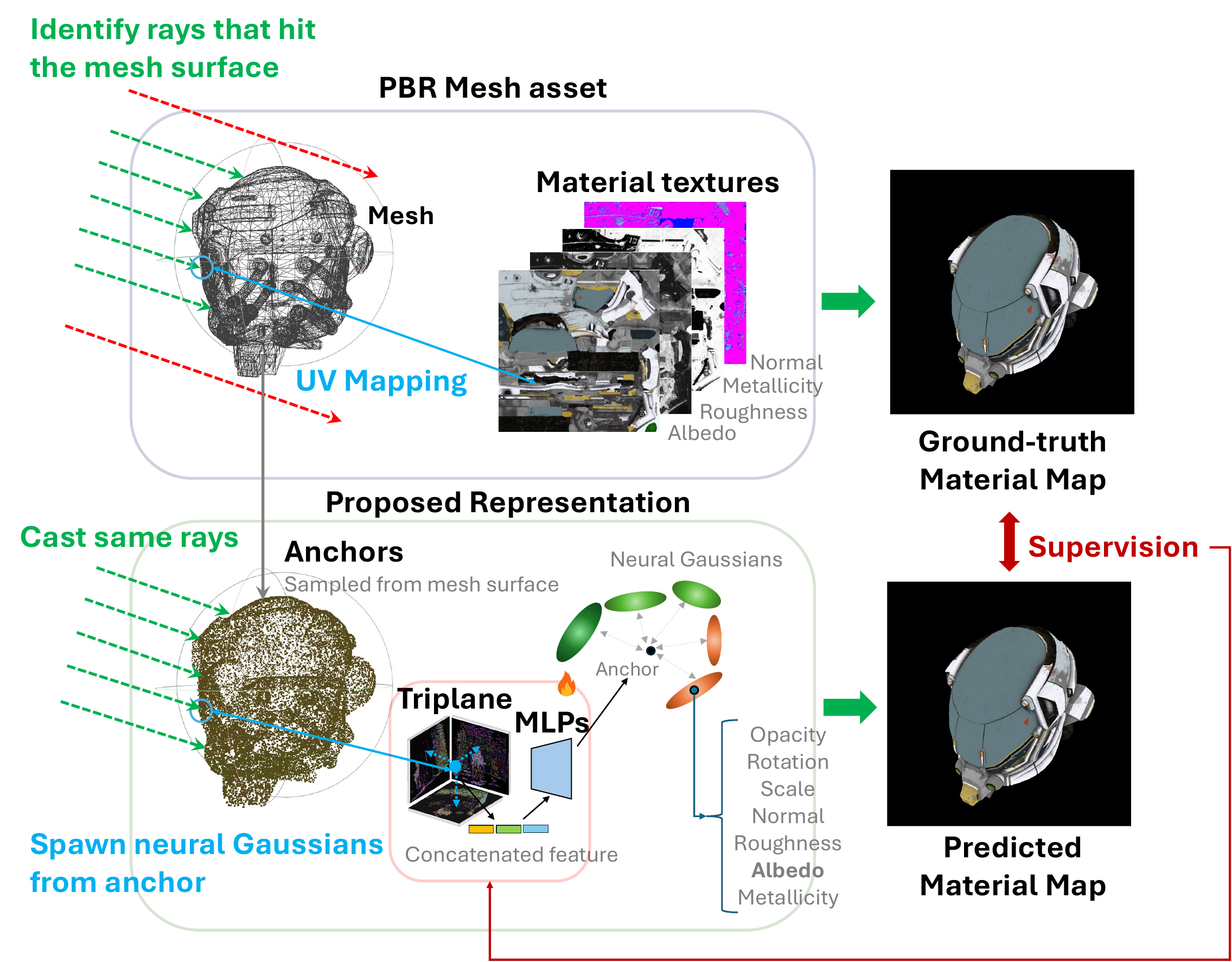}

   \caption{
    Overview of the proposed direct mesh-based supervision for converting 3D PBR mesh assets into triplane-based neural Gaussian Representation.}
   \label{fig1:overview}
\end{figure}

\begin{itemize}

\item We propose a relightable TV-GS representation that converts synthetic PBR mesh assets into a 3DGS-based format compatible with conventional video transmission pipelines. The representation compactly encodes neural Gaussian geometry, appearance, and BRDF material properties using triplanes and lightweight MLPs.

\item We introduce an efficient mesh-direct supervision strategy for transferring mesh material properties into TV-GS without PBR rendering or illumination decomposition. For each viewpoint, we identify rays that intersect the mesh surface and use their UV mappings to obtain ground-truth material values from the mesh textures; we then cast the same rays through TV-GS to spawn neural Gaussians and produce material predictions, which are supervised by the corresponding mesh-based ground truth to jointly optimize neural Gaussian positions and attributes through triplane and MLP updates.

\end{itemize}
Experimental results show that the proposed method achieves high-fidelity conversion of synthetic PBR mesh assets while producing a more compact and deployable representation than existing direct mesh-to-3DGS conversion approaches. This provides a practical pathway toward a common representation for synthetic and real-captured 3D assets.

\section{Preliminaries}
\label{sec:prelim}

\subsection{Physically-based Rendering (PBR)}

Physically based rendering (PBR) models light transport from illumination sources to the viewer through material interactions at each surface point. It is formulated by the rendering equation, in which outgoing radiance consists of emitted and reflected components, with the reflected term modeled by the bidirectional reflectance distribution function (BRDF). The PBR color of each surface point is computed as:

\begin{equation}
L_o(\boldsymbol{\omega}_o)=L_e(\boldsymbol{\omega}_o)+\int_{\Omega_h}\left(f_d+f_s(\boldsymbol{\omega}_o,\boldsymbol{\omega}_i)\right)L_i(\boldsymbol{\omega}_i)(\boldsymbol{\omega}_i\cdot \hat{\mathbf{n}})\,d\boldsymbol{\omega}_i
\label{eq1:pbr}
\end{equation}
Here, \(L_o\) denotes the outgoing radiance at each surface point. In the case of Gaussian Splatting, these radiance values are projected onto the image plane and composited per pixel using Gaussian weights and depth-aware alpha blending. The \(\boldsymbol{\omega}_i\) and \(\boldsymbol{\omega}_o\) denote the incoming and outgoing light directions, \(L_i\) denotes the incoming radiance and \(L_e\) accounts for self-emission. The \(\hat{\boldsymbol{n}}\) is the surface normal, \(\Omega_h\) is the hemisphere above the surface point. \(f_d\) and \(f_s\) are the diffuse and specular terms. In this work, we focus primarily on the reflected component of the rendering equation. Under the metallic-roughness model, the diffuse (\(f_d\)) and specular (\(f_s\)) terms are defined as

\begin{equation}
f_d=\frac{(1-\tilde{m})\,\boldsymbol{b}}{\pi}\left(1-F(\boldsymbol{\omega}_o,\boldsymbol{h})\right)
\end{equation}

\begin{equation}
f_s(\boldsymbol{\omega}_o,\boldsymbol{\omega}_i)=
\frac{D(\boldsymbol{h},r)\,F(\boldsymbol{\omega}_o,\boldsymbol{h})\,G(\boldsymbol{\omega}_i,\boldsymbol{\omega}_o,\boldsymbol{h},r)}
{(\hat{\boldsymbol{n}}\cdot\boldsymbol{\omega}_i)(\hat{\boldsymbol{n}}\cdot\boldsymbol{\omega}_o)}
\end{equation}
where \(\boldsymbol{b}\) is the albedo, \(r\) is the roughness, \(\tilde{m}\) is the metallicity, and \(\boldsymbol{h}=(\boldsymbol{\omega}_o+\boldsymbol{\omega}_i)/2\) is the half vector. \(D\), \(F\), and \(G\) denote the normal distribution, Fresnel, and geometry terms, respectively \cite{R3DG2023}. The key BRDF parameters of interest associated with each surface point are the surface normal \(\hat{\boldsymbol{n}} \in \mathbb{R}^{3}\), albedo \(\boldsymbol{b} \in \mathbb{R}^{3}\), metallicity \(\tilde{m} \in \mathbb{R}\), and roughness \(r \in \mathbb{R}\).

\begin{figure*}[t]
\centering
\includegraphics[width=1\textwidth]{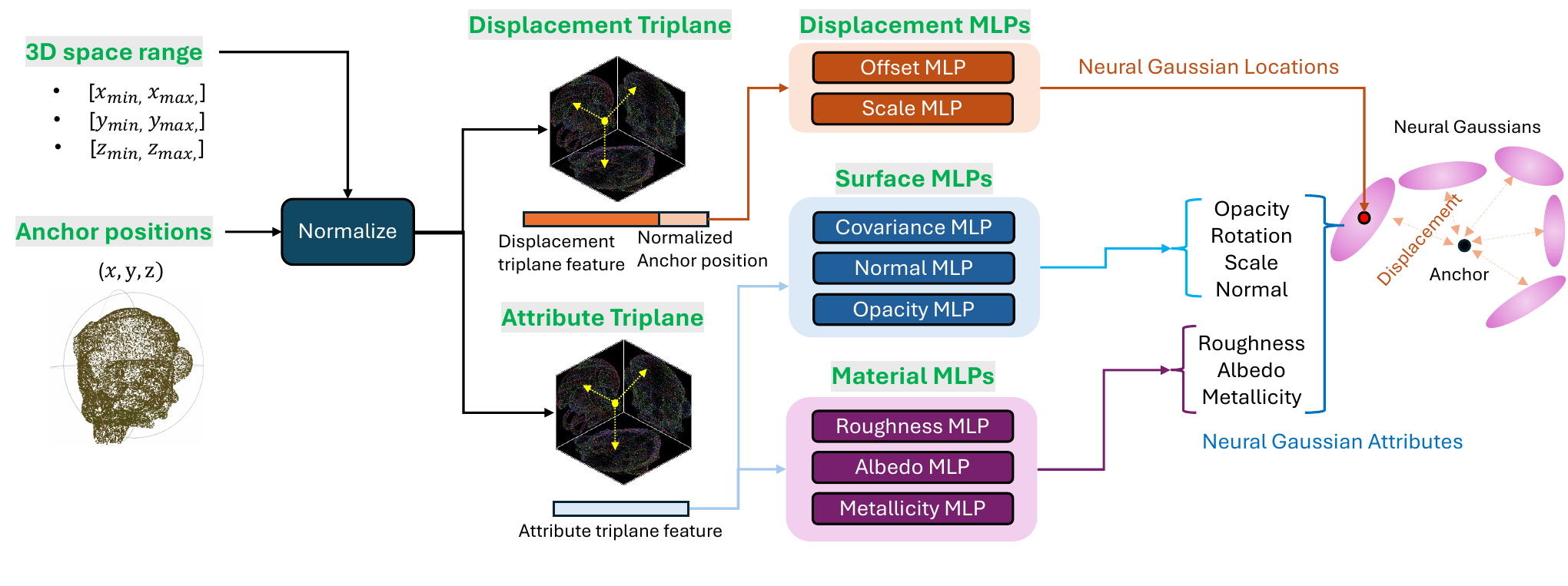}
\caption{\label{fig2:flowchart} Proposed relightable triplane-based Gaussian Splatting representation. Indicated in green text are the components included in the transmitted bitstream.}
\end{figure*}

\subsection{PBR Mesh Assets}
A PBR mesh asset represents a 3D surface using mesh geometry and UV-aligned texture maps. The mesh geometry is defined by vertex positions $\mathbf{V}=\{V_p\}_{p=0}^{N_V-1}$, where $V_p \in \mathbb{R}^3$ is the 3D position of the $p$-th vertex. Here, $N_V$ is the total number of mesh vertices. The mesh is also defined by face connectivity $\mathbf{C}_V \in \mathbb{R}^{N_F \times 3}$, where each row contains the three vertex indices of a triangular face and $N_F$ is the total number of faces.

The UV mapping is defined by texture coordinates $\mathbf{U}=\{U_q\}_{q=0}^{N_U-1}$, where $U_q \in \mathbb{R}^2$ is the 2D UV coordinate of the $q$-th point. Here, $N_U$ is the total number of UV coordinates. The UV mapping also includes UV connectivity $\mathbf{C}_U \in \mathbb{N}^{N_F \times 3}$, where each row contains the three UV-coordinate indices associated with a face.

Since both $\mathbf{C}_V$ and $\mathbf{C}_U$ are defined per face, each triangular face in 3D space is associated with a corresponding triangle in UV space. This mapping allows each surface point on the mesh to retrieve texture values from the aligned material maps, including albedo $\mathbf{M}_{\text{albedo}} \in \mathbb{R}^{H_U \times W_U \times 3}$, roughness $\mathbf{M}_{\text{roughness}} \in \mathbb{R}^{H_U \times W_U}$, metallicity $\mathbf{M}_{\text{metallicity}} \in \mathbb{R}^{H_U \times W_U}$, and normal $\mathbf{M}_{\text{normal}} \in \mathbb{R}^{H_U \times W_U \times 3}$, where $H_U$ and $W_U$ denote the texture-map height and width. These values define the material parameters and surface normal at each surface point and are used in Eq.~\ref{eq1:pbr} to compute PBR colors.

\section{Proposed Triplane-based Representation}

In this section, we present the proposed relightable representation used for direct PBR-mesh conversion. Built on TV-GS~\cite{tvgs}, it extends the original triplane-based neural Gaussian formulation to model BRDF material properties. We describe how neural Gaussian positions and attributes are derived from triplanes and MLPs in the resulting framework. Fig. \ref{fig2:flowchart} provides an overview of the proposed representation. As shown, the representation largely consists of anchor points, triplanes, and MLPs.
\subsection{Representation Overview}
\noindent\textbf{\underline{Anchor Positions}} We represent the scene with \(N_v\) anchors, indexed by \(v \in [0, N_v-1]\), where each anchor position \(\mathbf{x}_v=(x_v,y_v,z_v)\) captures local scene structure and serves as the basis for spawning \(N_k\) neural Gaussians per anchor, indexed by \(k \in [0, N_k-1]\). Anchors are defined within a bounded 3D space range, and $\hat{\mathbf{x}}_v=(\hat{x}_v,\hat{y}_v,\hat{z}_v)$ denotes the normalized anchor position used for triplane parameterization, with each coordinate scaled to the range $[0,1]$. Unlike the original TV-GS~\cite{tvgs}, which derives the final set of anchors through densification guided by image-space gradients, our anchors can be efficiently obtained by sampling the mesh surface for better alignment with the underlying geometry, as detailed in Sec. \ref{sec:mesh_surface_sampling}.

\noindent\textbf{\underline{Triplanes}} Normalized anchor positions \(\hat{\mathbf{x}}_v\) are projected onto two sets of triplanes: displacement triplanes \(\mathbf{M}^D=\{\mathbf{M}_{XY}^D,\mathbf{M}_{YZ}^D,\mathbf{M}_{XZ}^D\}\), which encode features for predicting neural Gaussian displacements relative to each anchor, and attribute triplanes \(\mathbf{M}^A=\{\mathbf{M}_{XY}^A,\mathbf{M}_{YZ}^A,\mathbf{M}_{XZ}^A\}\), which encode features for predicting neural Gaussian attributes, including surface-related properties such as opacity, covariance, and normal, as well as BRDF material properties such as roughness, albedo, and metallicity. Each triplane consists of XY, YZ, and XZ feature planes of size \(C_T \times H_T \times W_T\), where \(C_T\), \(H_T\), and \(W_T\) denote the channel dimension, height, and width of each plane, respectively. Features interpolated from the three planes are concatenated to form the displacement triplane feature \(\mathbf{f}_v^D \in \mathbb{R}^{3C_T}\) and the attribute triplane feature \(\mathbf{f}_v^A \in \mathbb{R}^{3C_T}\), which are then fed into MLPs to derive the corresponding neural Gaussian positions and attributes.

\noindent\textbf{\underline{MLPs}} MLPs interpret triplane features to predict neural Gaussian positions, appearance, and material properties. As shown in Fig.~\ref{fig2:flowchart}, the displacement features \(\mathbf{f}_v^{D}\), together with the normalized anchor position \(\hat{\mathbf{x}}_v\), are fed into the displacement MLPs, as in ~\cite{tvgs}. The displacement MLPs consist of an offset MLP and a scale MLP. The offset MLP predicts \(N_k\) offsets \(\mathbf{o}_{v,k} \in \mathbb{R}^3\), one for each neural Gaussian spawned from anchor \(v\), while the scale MLP predicts anchor-wise magnitude modulation vectors: a neural Gaussian position scale \(\mathbf{l}_v \in \mathbb{R}^3\) and a neural Gaussian size scale \(\mathbf{m}_v \in \mathbb{R}^3\).

The attribute feature \(\mathbf{f}_v^{A}\) is fed into MLPs that predict neural Gaussian attributes. In the original TV-GS, \(\mathbf{f}_v^{A}\), together with the view direction, is used to predict view-dependent opacity, covariance, and color. In contrast, here we predict surface-related attributes, including opacity, covariance, and normal, as view-invariant quantities so that the underlying surface representation remains consistent across viewpoints, which is essential for relighting. BRDF material properties, including albedo, roughness, and metallicity, are likewise predicted without view direction as input, as they represent intrinsic view-invariant surface properties. We further replace direct color prediction with prediction of surface normal and BRDF material properties, and compute color through a physically based renderer under novel viewpoints and environment lighting. Specifically, as shown in Fig.~\ref{fig2:flowchart}, the surface MLPs, consisting of the opacity, normal, and covariance MLPs, take \(\mathbf{f}_v^{A}\) as input and predict opacity \(\alpha_{v,k} \in \mathbb{R}\), normal \(\tilde{\mathbf{n}}_{v,k} \in \mathbb{R}^{3}\), and covariance parameters consisting of scale $\mathbf{s}_{v,k} \in \mathbb{R}^{3}$ and rotation quaternion $\mathbf{q}_{v,k} \in \mathbb{R}^{4}$. The material MLPs, consisting of the roughness, metallicity, and albedo MLPs, also take \(\mathbf{f}_v^{A}\) as input and predict roughness \(r_{v,k} \in \mathbb{R}\), metallicity \(\tilde{m}_{v,k} \in \mathbb{R}\), and albedo \(\mathbf{b}_{v,k} \in \mathbb{R}^{3}\).

\subsection{Neural Gaussian Derivation}
For a given camera pose, \(N_k\) neural Gaussians, indexed by \(k \in [0, N_k-1]\), are spawned from each visible anchor \(v \in \mathcal{V}\). Their positions and attributes are determined as follows:
\begin{align}
\text{Position:}\quad
\boldsymbol{\mu}_{v,k}
  &= \mathbf{x}_v + \mathbf{o}_{v,k}\mathbf{l}_v,
  \label{eq:ng-pos} \\
\text{Opacity:}\quad
\alpha_{v,k},
  \label{eq:ng-alpha} \\
\text{Rotation:}\quad
\mathbf{q}_{v,k},
  \label{eq:ng-rot} \\
\text{Scale:}\quad
\hat{\mathbf{s}}_{v,k}
  &= \mathbf{s}_{v,k}\mathbf{m}_v,
  \label{eq:ng-scale} \\
\text{Normal:}\quad
\tilde{\mathbf{n}}_{v,k},
  \label{eq:ng-normal} \\
\text{Albedo:}\quad
\mathbf{b}_{v,k},
  \label{eq:ng-albedo} \\
\text{Roughness:}\quad
r_{v,k},
  \label{eq:ng-rough} \\
\text{Metallicity:}\quad
\tilde{m}_{v,k}
  \label{eq:ng-metal}
\end{align}
These neural Gaussians are then rasterized and rendered through PBR under novel viewpoints and environment lighting to enable interactive relighting.

\subsection{YUV Packing and Compression}
\label{sec:yuv_packing}
The components indicated in green text in Fig.~\ref{fig2:flowchart} are transmitted in the bitstream. Anchor positions are compressed using octree coding~\cite{Graziosi2020AnOO}, while the 3D spatial range is signaled as metadata in the high-level syntax (HLS). The MLP parameters are quantized and compressed using LZMA~\cite{Salomon:2007:DCC}. The representation contains six triplanes, corresponding to the \(XY\), \(YZ\), and \(XZ\) planes for both the displacement and attribute branches. Each triplane has dimensions \(C_T \times H_T \times W_T\).

For dynamic meshes, the triplanes are quantized and packed side by side into the luma channel (\(Y\)) of a 10-bit 4:2:0 YUV video sequence, following the original TV-GS~\cite{tvgs}. In this packing, all triplanes for a frame are stored within a single YUV frame, allowing temporal redundancy across frames to be exploited by standard video codecs such as High Efficiency Video Coding (HEVC)~\cite{6316136} and Versatile Video Coding (VVC)~\cite{9503377}. Further details on packing and compression are provided in~\cite{tvgs}.

For static mesh assets, we instead arrange the triplanes to better exploit inter-frame prediction in the video codec. Specifically, the \(XY\), \(YZ\), and \(XZ\) planes are packed side by side within each channel, while channel groups and the two triplane types are distributed across multiple YUV frames. For example, when \(C_T=8\), each triplane type produces 8 packed frames, one per channel, and the two triplane types together form a 16-frame triplane video. This arrangement allows the codec to exploit correlations across channels and triplane types through inter prediction.
\section{Direct Mesh-based Supervision}
In this section, we present an efficient mesh-direct supervision method for learning a BRDF-incorporated, relightable TV-GS representation from mesh material properties. Unlike rendering-based pipelines that require illumination decomposition from images and produce relightable 3DGS representations with limited deployability, our method directly supervises TV-GS from the mesh, as illustrated in Fig. \ref{fig1:overview}.

\subsection{Anchor Derivation from Mesh Surface}
\label{sec:mesh_surface_sampling}
We initialize the anchor set by sampling points on the mesh surface. These anchors serve as the locations from which neural Gaussians are spawned, providing a structured basis for neural Gaussian generation. Given a triangulated mesh defined by vertex positions $\mathbf{V}=\{V_p\}_{p=0}^{N_V-1}$ and face connectivity $\mathbf{C}_V \in \mathbb{R}^{N_F \times 3}$, we sample $N_v$ initial anchors on the mesh surface. Sampling is performed in two stages: triangle selection followed by uniform sampling within the triangle.

First, each triangle $j$ with vertex indices $\mathbf{C}_V[j]=(a_j,b_j,c_j)$ is assigned an area
\begin{equation}
A_j = \frac{1}{2}\left\|(V_{b_j}-V_{a_j}) \times (V_{c_j}-V_{a_j})\right\|.
\end{equation}
Each triangle $j$ is then selected with probability proportional to its surface area:
\begin{equation}
p(j)=\frac{A_j}{\sum_{t=0}^{N_F-1} A_t},
\end{equation}
which ensures approximately uniform sampling density over the mesh surface. After selecting triangle $j$, a point is sampled uniformly within the triangle using barycentric coordinates. Specifically, we draw $u,v \sim U(0,1)$ and compute
\begin{equation}
w_0 = 1-\sqrt{u}, \quad
w_1 = \sqrt{u}(1-v), \quad
w_2 = \sqrt{u}v .
\end{equation}
This standard transformation produces barycentric weights corresponding to a point sampled uniformly over the triangle area. The resulting anchor position is obtained by barycentric interpolation of the triangle vertices:
\begin{equation}
\mathbf{x}_v =
w_0 V_{a_j}
+ w_1 V_{b_j}
+ w_2 V_{c_j}.
\end{equation}
Repeating this procedure $N_v$ times produces the initial anchor set $\{\mathbf{x}_v\}_{v=0}^{N_v-1}$, where $\mathbf{x}_v=(x_v,y_v,z_v)$. The number of anchors $N_v$ controls the sampling density over the mesh surface. In our experiments, we set $N_v=25{,}000$.


\subsection{Camera Ray Sampling}
\label{sec:ray_supervision}

Our mesh-asset--to--TV-GS conversion differs from conventional pipelines that train volumetric representations from a fixed set of multi-view images. Instead of relying on predefined camera poses, we leverage the full mesh geometry and supervise the representation along rays sampled around the object. While individual rays could provide supervision, neighboring rays jointly capture visibility and interactions across multiple neural Gaussians spawned from nearby anchors. Rather than constraining each Gaussian independently, we supervise the alpha-blended material values produced collectively by these Gaussians along the rays. This allows neural Gaussians to jointly optimize their spatial locations and attributes to match the ground-truth mesh material volume.

To obtain diverse viewpoints, camera centers are sampled on a sphere enclosing the mesh asset. Let the object bounding box be defined by ranges $[x_{\min},x_{\max}]$, $[y_{\min},y_{\max}]$, and $[z_{\min},z_{\max}]$. The center of this box is
\begin{equation}
\mathbf{c}_{\mathrm{box}}=
\left(
\frac{x_{\min}+x_{\max}}{2},
\frac{y_{\min}+y_{\max}}{2},
\frac{z_{\min}+z_{\max}}{2}
\right).
\end{equation}
We define $r_{\mathrm{box}}$ as the radius of the smallest sphere centered at $\mathbf{c}_{\mathrm{box}}$ that fully encloses the bounding box:
\begin{equation}
r_{\mathrm{box}}
=
\frac{1}{2}
\left\|
\begin{bmatrix}
x_{\max}-x_{\min}\\
y_{\max}-y_{\min}\\
z_{\max}-z_{\min}
\end{bmatrix}
\right\|_2 .
\end{equation}
Camera centers are then sampled uniformly on this sphere:
\begin{equation}
\mathbf{o}_c=\mathbf{c}_{\mathrm{box}}+r_{\mathrm{box}}\hat{\mathbf{d}}_c,
\end{equation}
where $\hat{\mathbf{d}}_c$ is a unit direction sampled uniformly on the sphere. Each sampled camera center $\mathbf{o}_c$, together with an orientation facing the object center $\mathbf{c}_{\mathrm{box}}$, defines a camera pose $\omega_c$.

For each camera pose $\omega_c$, rays are cast from the camera center through the pixels of the image plane, producing a set of viewing rays with different directions $\mathbf{d}_r$. A ray originating from camera center $\mathbf{o}_c$ with direction $\mathbf{d}_r$ is defined as
\begin{equation}
\mathbf{r}(s)=\mathbf{o}_c+s\mathbf{d}_r,\quad s\geq 0.
\end{equation}
Let $S_{\mathrm{vis}}$ denote the set of mesh triangles visible under camera pose $\omega_c$. Rasterization of $S_{\mathrm{vis}}$ identifies the subset of rays that intersect the mesh surface:
\begin{equation}
R(\omega_c)=
\left\{
\mathbf{r}\mid
\mathbf{r}(s)=\mathbf{o}_c+s\mathbf{d}_r,\ s\geq 0,\ \mathbf{r}\ \text{intersects}\ S_{\mathrm{vis}}
\right\}.
\end{equation}
Here, $\mathbf{d}_r\in\mathbb{R}^3$ is the unit direction vector associated with ray $\mathbf{r}$. These selected rays correspond to screen-space pixels whose viewing rays intersect the mesh surface, and only these rays are used for subsequent material supervision.

We further define the valid pixel set under pose $\omega_c$ as
\begin{equation}
\Omega_{\omega_c}
=
\left\{
x\in\Omega \mid \mathbf{r}_x \in R(\omega_c)
\right\},
\end{equation}
where $\Omega$ denotes the image domain and $\mathbf{r}_x$ is the viewing ray associated with pixel $x$.

By repeating this procedure over many sampled camera poses, we obtain broad surface coverage of the mesh. The rays that intersect the mesh surface define the valid supervision region used to train the representation from mesh-derived material values.
\begin{table*}[t]
\centering
\caption{Comparison of representation size and material volume reconstruction accuracy across different contents.}
\label{tab:comparison_contents}
\renewcommand{\arraystretch}{1.1}
\setlength{\tabcolsep}{4pt}
\footnotesize
\begin{tabular}{l l l l c c c}
\hline
Content & Method & Representation & Size & Albedo (dB) & Roughness (dB) & Metallicity (dB) \\
\hline
\multirow{2}{*}{Damaged Helmet}
& Mesh2Splat & 4.04M Gaussians & 293 MB & 26.56 & 26.03 & 23.13 \\
& Proposed & 25K anchors & \makecell[l]{24.6 MB (YUV-packed triplane);\\1.5 MB (VVC QP=0 encoded triplane)} & 30.84 & 30.41 & 27.78 \\
\hline
\multirow{2}{*}{Barramundi Fish}
& Mesh2Splat & 591K Gaussians & 43 MB & 34.76 & 35.95 & -- \\
& Proposed & 25K anchors & \makecell[l]{24.6 MB (YUV-packed triplane);\\1.1 MB (VVC QP=0 encoded triplane)} & 39.54 & 41.05 & -- \\
\hline
\multirow{2}{*}{Corset}
& Mesh2Splat & 3.38M Gaussians & 245 MB & 30.79 & 28.47 & 27.35 \\
& Proposed & 25K anchors & \makecell[l]{24.6 MB (YUV-packed triplane);\\1.0 MB (VVC QP=0 encoded triplane)} & 37.61 & 32.95 & 35.75 \\
\hline
\label{tab:recon}
\end{tabular}
\end{table*}

\begin{figure*}[t]
\centering
\includegraphics[width=1\textwidth]{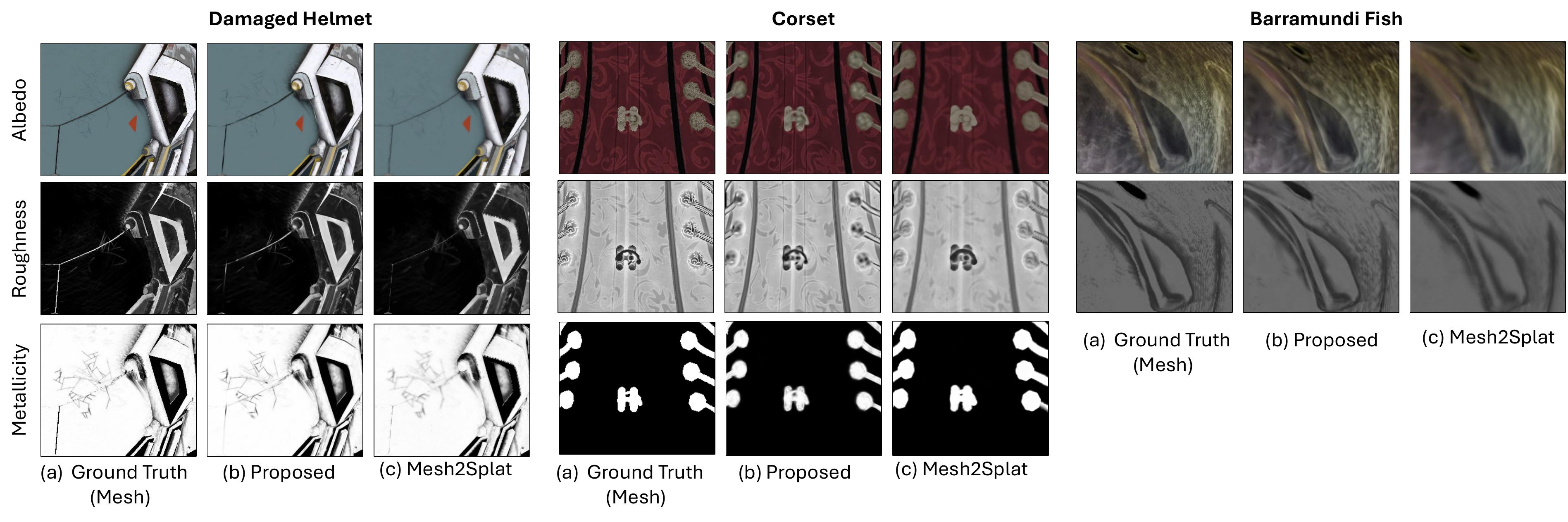}
\caption{\label{fig3:mat_viz} Visual comparison of predicted material maps at a test camera pose: (a) ground-truth mesh, (b) proposed method, and (c) Mesh2Splat. Since Barramundi Fish asset does not include a metallicity map, metallicity is not shown for that asset.}
\end{figure*}

\subsection{Loss Functions}

Each spawned neural Gaussian carries BRDF-related material attributes, including albedo $\mathbf{b}_{v,k}$, roughness $r_{v,k}$, metallicity $\tilde{m}_{v,k}$, and normal $\tilde{\mathbf{n}}_{v,k}$. For a given viewpoint $\omega_c$, these attributes are rasterized to produce predicted material maps $\hat{I}_p$, where $p \in \{\text{albedo},\text{roughness},\text{metallicity},\text{normal}\}$. The corresponding ground-truth maps $I_p$ are obtained from the mesh via UV mapping.

Since supervision is applied only to pixels whose viewing rays intersect the mesh surface, all losses are evaluated over the valid pixel set $\Omega_{\omega_c}$ defined in Sec.~\ref{sec:ray_supervision}. In practice, for each camera pose, the material values along mesh-intersecting rays are arranged into 2D predicted and ground-truth maps, while all other pixels are masked out. This allows standard image-space losses to be applied while ensuring that gradients are generated only from valid mesh-hit regions.
For material attributes $p \in \{\text{albedo},\text{roughness},\text{metallicity}\}$, we supervise the predicted maps using a combination of masked L1 and masked SSIM losses:
\begin{equation}
L_{\text{material}}
=
\sum_{p \in \{\text{albedo},\text{roughness},\text{metallicity}\}}
\left(
\lambda_1 L_1^{(p)}
+
\lambda_{\text{SSIM}} L_{\text{SSIM}}^{(p)}
\right),
\end{equation}
where
\begin{equation}
L_1^{(p)}
=
\frac{1}{|\Omega_{\omega_c}|}
\sum_{x \in \Omega_{\omega_c}}
\|\hat{I}_p(x)-I_p(x)\|_1,
\end{equation}
and
\begin{equation}
L_{\text{SSIM}}^{(p)}
=
1-\mathrm{SSIM}_{\Omega_{\omega_c}}(\hat{I}_p,I_p).
\end{equation}
Here, $\mathrm{SSIM}_{\Omega_{\omega_c}}(\hat{I}_p,I_p)$ denotes SSIM evaluated over the valid pixel region $\Omega_{\omega_c}$.
For the normal map, we use a masked mean squared error loss:
\begin{equation}
L_{\text{normal}}
=
\frac{1}{|\Omega_{\omega_c}|}
\sum_{x \in \Omega_{\omega_c}}
\left\|
\hat{I}_{\text{normal}}(x)-I_{\text{normal}}(x)
\right\|_2^2.
\end{equation}
Since both predicted and ground-truth normals are unit vectors, this loss is equivalent to minimizing the angular difference between them:
\begin{equation}
L_{\text{normal}}
=
\frac{2}{|\Omega_{\omega_c}|}
\sum_{x \in \Omega_{\omega_c}}
\left(1-\cos\theta(x)\right),
\end{equation}
where $\theta(x)$ denotes the angle between the predicted and ground-truth normal vectors at pixel $x$. For a given viewpoint $\omega_c$, let $\mathcal{V}(\omega_c)$ denote the set of visible anchors participating in rasterization under that pose. To prevent excessive Gaussian displacement and scale magnitudes, we add a regularization term:
\begin{equation}
L_{\text{reg}}
=
\frac{1}{|\mathcal{V}(\omega_c)|}
\sum_{v\in\mathcal{V}(\omega_c)}
\|\mathbf{m}_v\|_2
+
\frac{1}{|\mathcal{V}(\omega_c)|}
\sum_{v\in\mathcal{V}(\omega_c)}
\|\mathbf{l}_v\|_2.
\end{equation}
The total loss is given as
\begin{equation}
L_{\text{total}}
=
L_{\text{material}}
+
\lambda_{\text{normal}}L_{\text{normal}}
+
\lambda_{\text{reg}}L_{\text{reg}}.
\end{equation}

\begin{figure*}[t]
\centering
\includegraphics[width=1\textwidth]{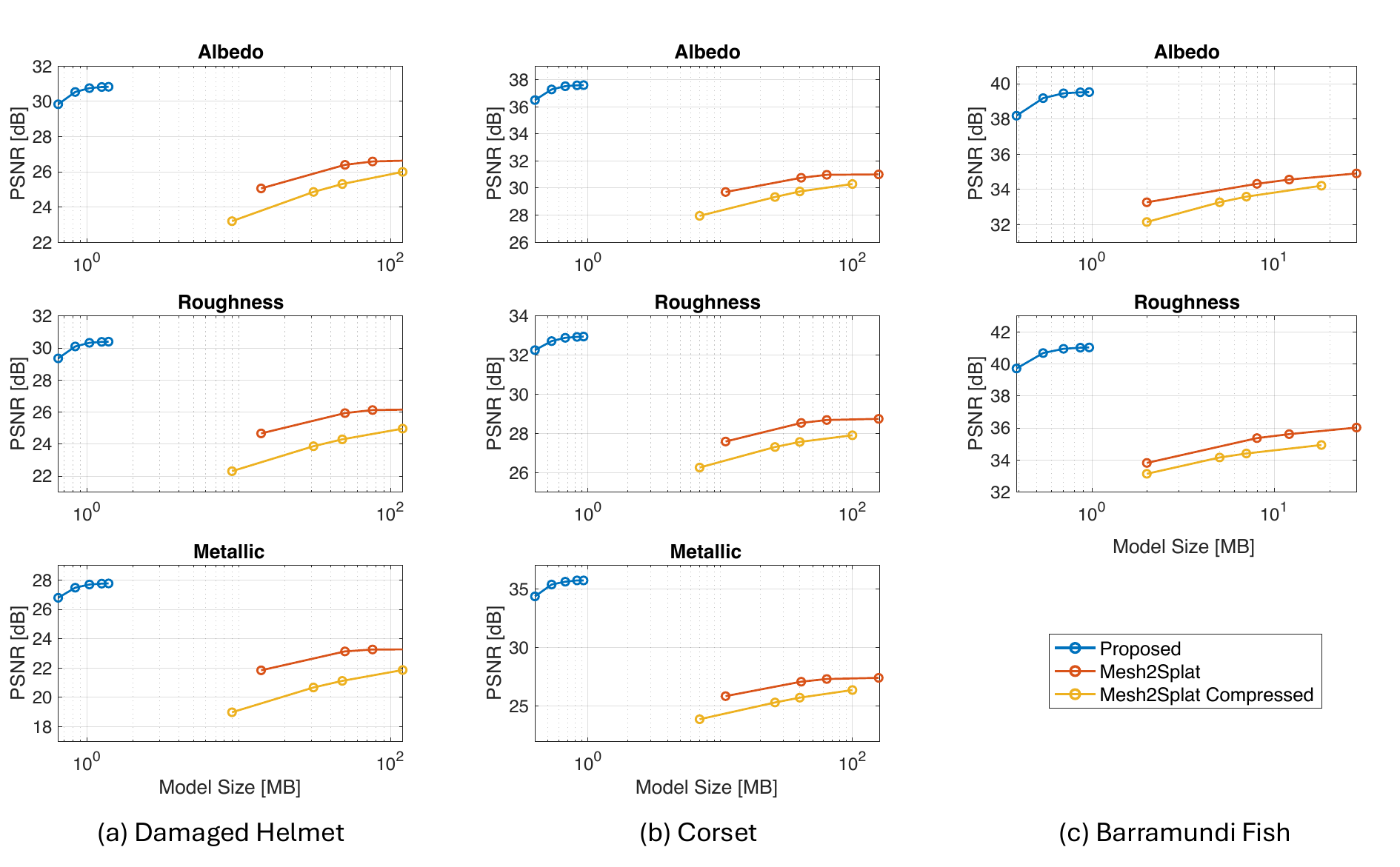}
\caption{\label{fig4: RD} Rate--distortion (RD) performance across different contents and material properties. Since Barramundi Fish asset does not include a metallicity map, the metallicity RD curve is not shown for that asset.}
\end{figure*}

\section{Experiments}
\subsection{Experimental Setup}
\noindent\textbf{\underline{Dataset}} We evaluated the methods on three glTF assets --- Damaged Helmet, Corset, and Barramundi Fish --- from the Khronos glTF Sample Assets repository~\cite{khronos_gltf_sample_assets_2023}. In this work, we focus on the reflective component of the PBR model using the canonical metallic-roughness material representation provided with each asset, including albedo, metallicity and roughness. Emissive textures, when present, were not used in the experiments. Among the evaluated assets, Barramundi Fish does not provide a metallicity map.

\noindent\textbf{\underline{Implementation Details}} For all assets, we used triplanes with dimensions $(C_T, H_T, W_T) = (8, 256, 256)$. We set $N_k=10$, having 10 neural Gaussians  spawned from each anchor. The loss weights were set to $\lambda_1 = 0.8$, $\lambda_{\text{SSIM}} = 0.2$, $\lambda_{\text{normal}} = 1$, and $\lambda_{\text{reg}} = 0.001$. The anchor sampling density on the mesh surface was set to $N_v = 25{,}000$. For training, we sampled 1000 camera poses on the sphere enclosing each mesh asset, and for testing, we used 100 non-overlapping camera poses. The models were trained for 30k iterations.

\noindent\textbf{\underline{Video Coding Configuration}} Since the mesh assets are static, we packed the \(XY\), \(YZ\), and \(XZ\) planes side by side, while the channel groups and triplane types were arranged across multiple YUV frames, as described in Sec.~\ref{sec:yuv_packing}. We used two triplane types with \(C_T=8\), resulting in a 16-frame YUV triplane video. To encode the triplane video, we used the VVC reference software (VTM-23.0). All experiments were conducted under the Low-Delay P (LDP) configuration with \(QP \in \{4, 7,12,17,22\}\).

\subsection{Material Volume Conversion Accuracy}
We compared our method with Mesh2Splat~\cite{mesh2splat}, a state-of-the-art approach for converting PBR meshes into relightable 3DGS representations. Similar to our method, Mesh2Splat directly transfers mesh material properties to 3DGS attributes without relying on rendering or illumination decomposition. Mesh2Splat also provides controls over model size, including a quality parameter that adjusts the sampling density and a compression option based on 8-bit integer quantization of BRDF parameters. To evaluate conversion fidelity prior to any lossy compression, we compared both methods under their highest-quality settings: quality level 1 without compression for Mesh2Splat, and the pre-lossy-compression representation for our method. Table~\ref{tab:recon} summarizes material prediction performance over 100 sampled test views for different contents. As shown, Mesh2Splat relies on a very dense representation, using 3M to 4M Gaussians depending on the content, which results in model sizes exceeding 200 MB. In contrast, the proposed method represents each scene using 25K anchors, yielding a much more compact representation: 24.6 MB after triplane YUV packing and 1 to 1.5 MB after QP=0 encoding. Despite this substantial reduction in size, the proposed method reconstructs the material volume more accurately, achieving PSNR improvements of approximately 4 to 8 dB over Mesh2Splat across the 100 test views. Fig.~\ref{fig3:mat_viz} shows a visual comparison of the predicted material maps at a test camera pose for (a) the ground-truth mesh, (b) the proposed method, and (c) Mesh2Splat. The proposed method preserves fine material details more faithfully, whereas Mesh2Splat presents blurrier textures and more jagged boundaries.


\subsection{Rate-Distortion (RD) Performances}
To evaluate performance under compression, we encoded our method using VVC with $QP \in \{4, 7, 12, 17, 22\}$. For Mesh2Splat, we varied the quality parameter over $\{0.8, 0.5, 0.4, 0.2\}$ and also evaluated its compression option. Fig.~\ref{fig4: RD} shows the resulting rate--distortion (RD) curves across different assets and material properties, where the x-axis is plotted on a logarithmic scale. Across all cases, the proposed method outperforms Mesh2Splat by a substantial margin, delivering significantly higher PSNR at at least $10\times$ lower bitrate.

\subsection{Novel Environment Relighting}
\begin{figure}[t]
  \centering

   \includegraphics[width=1\linewidth]{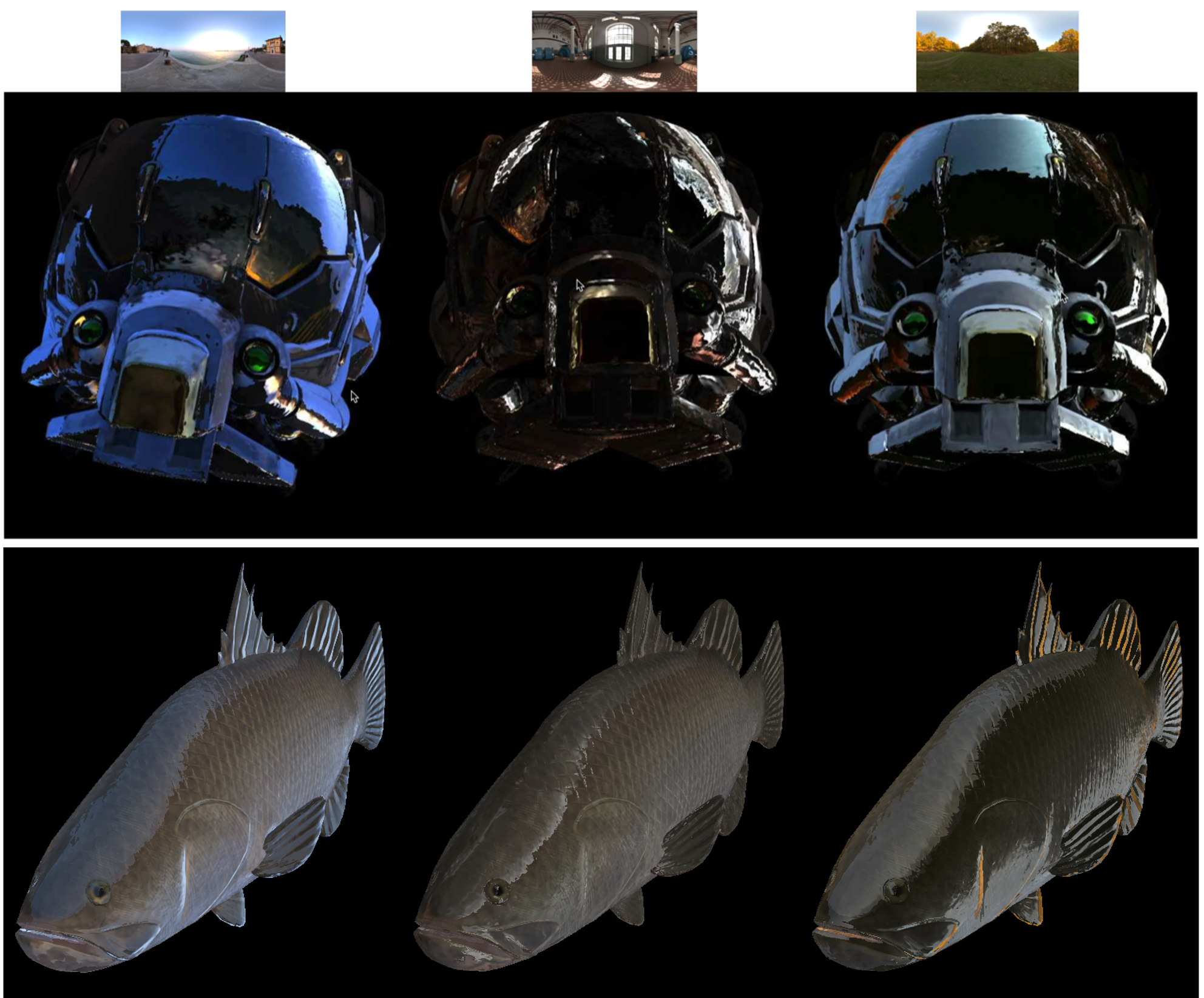}

   \caption{
   Relight results under different environment lights. }
   \label{fig5:relight}
\end{figure}

We evaluated the relighting capability of the proposed method by integrating the trained representation with a physically based renderer. Specifically, we adopted the glTF image-based lighting (IBL) pipeline~\cite{khronos_gltf_ibl_sampler_2020} to render the reconstructed materials under novel environment illumination. To improve efficiency, we employed deferred rendering, where material maps were first rasterized into a G-buffer and shading was then evaluated once per pixel rather than per Gaussian. Fig.~\ref{fig5:relight} shows the assets relit under different environment lights. The results demonstrate that the trained model faithfully reflects the color and intensity of the environment onto the asset, confirming reliable relighting under novel illumination with physically plausible reflections and shading.

\section{Conclusion}

In this paper, we present a framework for converting physically based mesh assets into TV-GS, a deployable 3DGS-based volumetric representation that is compatible with existing 2D video transmission pipelines. Our approach extends the TV-GS representation to predict per-Gaussian material attributes—including albedo, metallicity, roughness, and normals—so the resulting neural Gaussians can be rendered with a physically based renderer under novel viewpoints and environment lighting. To achieve this efficiently, we avoid the conventional render-and-retrain pipeline and instead sample anchors from the mesh surface, sample camera views around the object, identify mesh-intersecting rays, and use mesh-derived material supervision to optimize the triplanes and MLPs for high-fidelity conversion. By converting meshes—along with their material-defined physical attributes—into a compact triplane/MLP representation, the framework enables volumetric scenes to be distributed and experienced interactively across diverse platforms. Importantly, this common TV-GS representation enables scene composition between synthetic meshes and real-captured content, laying the groundwork for generative spatial experiences.
{
    \small
    \bibliographystyle{unsrtnat}
    \bibliography{main}

@String(CVPR= {IEEE Conf. Comput. Vis. Pattern Recog.})

@String(ICCV= {Int. Conf. Comput. Vis.})

@String(CVPR  = {CVPR})

@String(ICCV  = {ICCV})

@article{3DGS,
  title={3{D} {G}aussian Splatting for Real-Time Radiance Field Rendering.},
  author={Kerbl, Bernhard and Kopanas, Georgios and Leimk{\"u}hler, Thomas and Drettakis, George},
  journal={ACM Trans. Graph.},
  volume={42},
  number={4},
  pages={139--1},
  year={2023}
}

@misc{khronos_gltf_sample_assets_2023,
  author       = {{Khronos Group}},
  title        = {{glTF Sample Assets}},
  year         = {2023},
  publisher    = {GitHub},
  howpublished = {\url{https://github.com/KhronosGroup/glTF-Sample-Assets}},
  note         = {Sample models for the glTF format; accessed Mar., 2026}
}

@misc{khronos_gltf_ibl_sampler_2020,
  author       = {{Khronos Group}},
  title        = {glTF IBL Sampler: Image-based lighting reference implementation for glTF},
  year         = {2020},
  howpublished = {\url{https://github.com/KhronosGroup/glTF-IBL-Sampler}},
  note         = {The Khronos Group Inc., accessed Mar., 2026}
}

@mastersthesis{mesh2splat,
author = {Scolari, Stefano},
title = {Mesh2Splat: Gaussian Splatting from 3D Geometry and Materials},
school = {KTH Royal Institute of Technology},
year = {2024},
url = {https://urn.kb.se/resolve?urn=urn:nbn:se:kth:diva-359582}
}

@article{R3DG2023,
    author    = {Gao, Jian and Gu, Chun and Lin, Youtian and Zhu, Hao and Cao, Xun and Zhang, Li and Yao, Yao},
    title     = {Relightable 3D Gaussian: Real-time Point Cloud Relighting with BRDF Decomposition and Ray Tracing},
    journal   = {arXiv:2311.16043},
    year      = {2023},
}

@inproceedings{sgs,
  title={Scaffold-{GS}: Structured 3{D} {G}aussians for view-adaptive rendering},
  author={Lu, Tao and Yu, Mulin and Xu, Linning and Xiangli, Yuanbo and Wang, Limin and Lin, Dahua and Dai, Bo},
  booktitle={Proceedings of the IEEE/CVF CVPR},
  pages={20654--20664},
  year={2024}
}

@INPROCEEDINGS{tvgs,
  author={Kathariya, Birendra and Lee, Dae Yeol and Huang, Tsung-Wei and Shao, Tong and Yin, Peng and Su, Guan-Ming},
  booktitle={2026 International Conference on Computing, Networking and Communications (ICNC)}, 
  title={T{V-GS}: Triplane Video-based Dynamic 3{D} {G}aussian Splatting Representation for 2{D} Video Coding}, 
  year={2026},
  volume={},
  number={},
  pages={}
  
}

@inproceedings{survey1,
  title={Gaussian Splatting: State-of-The-Arts and Future Trends},
  author={Kathariya, Birendra and Lee, Dae Yeol and Huang, Tsung-Wei and Shao, Tong and Yin, Peng and Su, Guan-Ming},
  booktitle={2025 International Conference on Computing, Networking and Communications (ICNC)},
  pages={876--881},
  year={2025},
  organization={IEEE}
}

@article{survey2,
  title={3d gaussian splatting: Survey, technologies, challenges, and opportunities},
  author={Bao, Yanqi and Ding, Tianyu and Huo, Jing and Liu, Yaoli and Li, Yuxin and Li, Wenbin and Gao, Yang and Luo, Jiebo},
  journal={IEEE Transactions on Circuits and Systems for Video Technology},
  volume={35},
  number={7},
  pages={6832--6852},
  year={2025},
  publisher={IEEE}
}

@inproceedings{survey3,
  title={3dgs. zip: A survey on 3d gaussian splatting compression methods},
  author={Bagdasarian, Milena T and Knoll, Paul and Li, Y and Barthel, Florian and Hilsmann, Anna and Eisert, Peter and Morgenstern, Wieland},
  booktitle={Computer Graphics Forum},
  volume={44},
  number={2},
  pages={e70078},
  year={2025},
  organization={Wiley Online Library}
}

@inproceedings{hac,
	title={Hac: Hash-grid assisted context for 3d gaussian splatting compression},
	author={Chen, Yihang and Wu, Qianyi and Lin, Weiyao and Harandi, Mehrtash and Cai, Jianfei},
	booktitle={Proc. Eur. Conf. Comput. Vis.},
	pages={422--438},
	year={2025},
	organization={Springer}
}

@article{gsid,
  title={GS-ID: Illumination Decomposition on Gaussian Splatting via Diffusion Prior and Parametric Light Source Optimization},
  author={Du, Kang and Liang, Zhihao and Wang, Zeyu},
  journal={arXiv preprint arXiv:2408.08524},
  year={2024}
}

@inproceedings{gsir,
  title={Gs-ir: 3d gaussian splatting for inverse rendering},
  author={Liang, Zhihao and Zhang, Qi and Feng, Ying and Shan, Ying and Jia, Kui},
  booktitle={Proc. IEEE/CVF Conf. Comput. Vis. Pattern Recognit.},
  pages={21644--21653},
  year={2024}
}

@inproceedings{gShader,
  title={Gaussianshader: 3d gaussian splatting with shading functions for reflective surfaces},
  author={Jiang, Yingwenqi and Tu, Jiadong and Liu, Yuan and Gao, Xifeng and Long, Xiaoxiao and Wang, Wenping and Ma, Yuexin},
  booktitle={Proc. IEEE/CVF Conf. Comput. Vis. Pattern Recognit.},
  pages={5322--5332},
  year={2024}
}

@inproceedings{sog,
  title={Compact 3d scene representation via self-organizing gaussian grids},
  author={Morgenstern, Wieland and Barthel, Florian and Hilsmann, Anna and Eisert, Peter},
  booktitle={Proc. Eur. Conf. Comput. Vis.},
  pages={18--34},
  year={2025},
  organization={Springer}
}

@article{v3,
  title={V\^{} 3: Viewing Volumetric Videos on Mobiles via Streamable 2D Dynamic Gaussians},
  author={Wang, Penghao and Zhang, Zhirui and Wang, Liao and Yao, Kaixin and Xie, Siyuan and Yu, Jingyi and Wu, Minye and Xu, Lan},
  journal={ACM Trans. Graph.},
  volume={43},
  number={6},
  pages={1--13},
  year={2024},
  publisher={ACM New York, NY, USA}
}

@book{Salomon:2007:DCC,
    author = {Salomon, David},
    address = {London},
    booktitle = {Data Compression: The Complete Reference},
    edition = {4th},
    isbn = {9781846286032},
    language = {eng},
    publisher = {Springer},
    title = {Data Compression: The Complete Reference},
    year = {2007},
    doi={https://doi.org/10.1007/978-1-84628-603-2}
}

@ARTICLE{6316136,
	author={Sullivan, Gary J. and Ohm, Jens-Rainer and Han, Woo-Jin and Wiegand, Thomas},
	journal={IEEE Trans. Circuits Syst. Video Technol.}, 
	title={Overview of the High Efficiency Video Coding ({HEVC}) Standard}, 
	year={2012},
	volume={22},
	number={12},
	pages={1649-1668},
	doi={10.1109/TCSVT.2012.2221191}}

@ARTICLE{9503377,
	author={Bross, Benjamin and Wang, Ye-Kui and Ye, Yan and Liu, Shan and Chen, Jianle and Sullivan, Gary J. and Ohm, Jens-Rainer},
	journal={IEEE Trans. Circuits Syst. Video Technol.}, 
	title={Overview of the Versatile Video Coding ({VVC}) Standard and its Applications}, 
	year={2021},
	volume={31},
	number={10},
	pages={3736-3764},
	doi={10.1109/TCSVT.2021.3101953}}

@article{Graziosi2020AnOO,
  title={An overview of ongoing point cloud compression standardization activities: video-based ({V-PCC}) and geometry-based ({G-PCC})},
  author={Danillo Bracco Graziosi and Ohji Nakagami and Shinroku Kuma and Alexandre Zaghetto and Teruhiko Suzuki and Ali J. Tabatabai},
  journal={APSIPA Trans. Signal Inf. Process.},
  year={2020},
  volume={9},
}

@InProceedings{lee2025compression3dgaussiansplatting,
    author    = {Lee, Soonbin and Shu, Fangwen and Sanchez, Yago and Schierl, Thomas and Hellge, Cornelius},
    title     = {Compression of 3{D} {G}aussian Splatting with Optimized Feature Planes and Standard Video Codecs},
    booktitle = {Proceedings of the IEEE/CVF International Conference on Computer Vision (ICCV)},
    month     = {October},
    year      = {2025},
    pages     = {25496-25505}
}
}


\end{document}